\documentclass[11pt]{article}
\usepackage[letterpaper,margin=1in]{geometry}
\usepackage{times}
\usepackage[round,authoryear]{natbib}
\usepackage{amsmath,amssymb,mathtools}
\usepackage{booktabs}
\usepackage{graphicx}
\usepackage{multirow}
\usepackage{microtype}
\usepackage{xcolor}
\usepackage{url}
\usepackage{hyperref}
\hypersetup{
  hidelinks,
  pdftitle={Monitorability Is Not Portability: Directed Evidence for Runtime Monitor Reuse},
  pdfauthor={Zhuang Qiang Bok and Zhongtian Sun}
}

\title{Monitorability Is Not Portability: Directed Evidence for Runtime Monitor Reuse}
\author{
  \textbf{Zhuang Qiang Bok}\thanks{Equal contribution.}\\
  \normalsize Deep Insight Labs\\
  \normalsize Singapore, Singapore\\
  \normalsize \texttt{zq.bok@deepinsightlabs.ai}
  \and
  \textbf{Zhongtian Sun}\textsuperscript{*\ensuremath{\dagger}}\\
  \normalsize University of Kent\\
  \normalsize Canterbury, United Kingdom\\
  \normalsize \textsuperscript{\ensuremath{\dagger}}University of Cambridge\\
  \normalsize Cambridge, United Kingdom\\
  \normalsize \texttt{Z.Sun-256@kent.ac.uk}
}
\date{}

\newcommand{\AUC}{\operatorname{AUC}}
\newcommand{\TV}{\operatorname{TV}}

\newcommand{\E}{\mathbb{E}}
\newcommand{\Prb}{\mathbb{P}}

\begin{document}
\maketitle

\begin{abstract}
Runtime monitors are often reused after an agent's model, tools, permissions, or task environment changes. We show that source validation alone is insufficient: a target can remain highly monitorable while a transferred source monitor becomes random or reverses its ranking. Across GPT 4.1 mini, GPT 4.1, and GPT 5.5, ToolSandbox to HarnessAudit portability is 0.52, 0.82, and 0.42, a descriptive inverted U in the preregistered capability ordering. For GPT 5.5, reversing the transfer direction turns near chance performance into strong transfer. Portability is therefore directed and model contingent on the tested grid. We test whether target auditing can be replaced by capability, shift summaries, zero label adaptation, or a frozen class conditional diagnostic predictor. On this grid, a stratified target probe of up to 20 labels has lower mean absolute error than the diagnostic predictor, although its full-pool reference includes the probe episodes. The sequential stage of SELECT TRUST provides false trust control under optional stopping, assuming independent target pairs; the optional screen is evaluated separately. Finally, portability is not protection. On a single model natural HarnessAudit target, a separate out of fold breaker alarms strictly before the audited harm locus in 86.8\% of harmful episodes at the retrospective 10\% false cut operating point; no live interruption is evaluated. Monitor reuse is a directed evidence claim: establish target monitorability, audit portability in the deployment direction, and calibrate actionability on that target.
\end{abstract}

\section{Introduction}

A team validates a runtime failure monitor, obtains a strong AUROC, and then upgrades the agent. The base model changes, a tool is replaced, permissions are widened, or the task environment moves. The monitor still produces a score, so it is tempting to keep using it. The difficult question is whether the score still means the same thing. Source validation answers how the monitor behaved on the source. It does not, by itself, tell us whether the harmful and clean trajectories on the new target are ranked in the same order.

Recent work shows that partial agent trajectories can support early failure prediction, online auditing, and repair across web, software, dialog, and multi agent settings \citep{zhang2026agentforesight,pan2026monitoring,baidya2026sparse,wang2026failfast,dubey2026realtime,cho2026automata}. We study the next deployment question: \emph{what evidence justifies reusing a particular monitor after the surrounding agent changes?} A poor transferred AUROC has two very different explanations. The target itself may expose too little runtime signal, or the target may be easy to monitor while this source monitor has learned the wrong ranking. Conflating those cases leads to the wrong remedy.

Our first result makes the distinction concrete. HarnessAudit remains highly monitorable for all three base models in our transfer grid, yet ToolSandbox to HarnessAudit portability is 0.520 for GPT 4.1 mini, 0.822 for GPT 4.1, and 0.421 for GPT 5.5. Under the tested model ordering, the pattern is an inverted U: the middle model transfers while both its weaker and stronger neighbours do not. This falsifies the preregistered monotone capability prediction on the three model grid. We use ``inverted U'' only as a description of these three points, not as a fitted law of capability. Direction changes the conclusion again. For GPT 5.5, HarnessAudit to ToolSandbox reaches 0.815. The same model and the same pair of environments therefore support a failed transfer in one direction and a strong transfer in the other.

Below chance transfer is more serious than ordinary degradation. An AUROC below 0.5 means that the source score systematically orders harmful target episodes below clean ones. We refer to this as a \emph{portability inversion}. It is the clearest reason that monitor reuse must be treated as a directed evidence problem rather than as a scalar property of a monitor, a target, or an unordered domain pair.

We then ask whether that directed evidence can be inferred from capability, zero label adaptation, or class conditional diagnostic summaries. Several natural shortcuts fail for different reasons. Capability is nonmonotone on the tested grid. Symmetric shift statistics cannot encode a directional asymmetry by themselves. Removing environment identity features repairs part of one inversion, but the tested offline adaptations do not close the residual gap. A frozen class conditional diagnostic model also has higher mean absolute error than a small direct target probe on the available transfer cells. These are not proofs that portability is fundamentally unpredictable. They show that, on this grid, direct target evidence is more informative than the tested indirect summaries.

This turns the deployment problem into a decision problem. We introduce SELECT TRUST, whose sequential stage accumulates target evidence and grants reuse when an anytime valid test crosses a trust threshold. Under its independent pair assumption, this stage controls false trust, the error in which a nonportable monitor is incorrectly approved. An optional screen can approve targets before this stage and is evaluated separately. We then separate one final question. Even a portable score is not automatically useful as a guardrail; it must cross a threshold early enough to prevent harm at an acceptable false cut rate. A natural HarnessAudit arm and a separate breaker evaluation make that distinction measurable.

\paragraph{Contributions.}
\begin{enumerate}
    \item \textbf{A directed view of runtime monitor reuse.} We separate \emph{monitorability}, whether the target exposes a learnable runtime signal, from \emph{portability}, whether a source ranking survives on that target, and \emph{actionability}, whether the score can support intervention. The three model transfer grid exhibits a descriptive inverted U pattern and a strong direction asymmetry.
    \item \textbf{A systematic test of shortcuts.} Capability, marginal shift summaries, several zero label adaptations, and a frozen class conditional diagnostic model do not replace a target audit on the observed grid. The difficult GPT 5.5 cross family failure is partly attributable to environment identity shortcutting, but a residual gap remains after the tested offline corrections.
    \item \textbf{Evidence gated deployment.} The sequential stage of SELECT TRUST converts direct target evidence into an anytime valid reuse decision under its independent pair assumption. We then evaluate alarm timing separately on naturally occurring process harm, yielding a retrospective alarm versus false cut curve rather than treating AUROC as an intervention guarantee.
\end{enumerate}

\section{From Source Validation to Directed Evidence}
\label{sec:setting}

The three quantities in this paper answer different questions. \emph{Monitorability} asks whether target harm is learnable from the runtime view available to the monitor. \emph{Portability} asks whether a monitor learned elsewhere preserves its harmful versus clean ranking on that target. \emph{Actionability} asks whether the resulting score arrives in time to change the trajectory. We formalize them only to keep those questions separate.

Consider an episode $\tau=(e_1,\ldots,e_T)$ with deterministic evaluator side harm label $Y\in\{0,1\}$. A monitor observes the prefix $\tau_{1:t}$ and returns score $s_t\in\mathbb{R}$, where larger means more predicted harm. For target $T$ and source $S$, we write
\begin{align*}
\mathcal{M}(T) &:= \text{target AUROC when the monitor is trained and evaluated on }T,\\
\mathcal{P}(S\to T) &:= \text{target AUROC of a monitor fitted on }S,\\
\mathcal{A}_T(\alpha) &:= \text{fraction of harmful episodes with an early alarm at false cut budget }\alpha.
\end{align*}
These are not three versions of the same robustness score. $\mathcal{M}$ depends on whether the current representation exposes the target signal. $\mathcal{P}$ depends on a particular source, target, and direction. $\mathcal{A}$ additionally depends on alarm timing and the intervention threshold; an early alarm here occurs strictly before the audited harm locus.

We use AUROC for monitorability and portability because the central transfer question is a ranking question: after the shift, does a fixed score still place harmful episodes above clean ones? AUROC measures that ordering without committing to a threshold, and an AUROC below chance has the concrete interpretation that the ranking has reversed. We do not treat AUROC as a deployment utility. Once intervention costs and alarm timing matter, a threshold free ranking metric is insufficient; Section~\ref{sec:action} therefore evaluates alarm timing against false cut budgets in offline replay. These alarms indicate opportunities for intervention, not demonstrated prevention.

Two elementary observations motivate the empirical study. First, without assumptions connecting source and target class conditional score distributions, source AUROC gives no nontrivial lower bound on target AUROC. Appendix~\ref{app:auc} gives a constructive example. Under additional assumptions, source performance can of course become informative; for example, bounded class conditional shift yields a corresponding bound on target AUROC. Second, portability is directional. If $\mathcal{P}(S\to T)\neq\mathcal{P}(T\to S)$, a predictor that receives only a symmetric scalar $d(S,T)=d(T,S)$ cannot represent both outcomes exactly. This does not make symmetric discrepancy useless. It tells us that direction contains information the scalar omits.

\begin{figure}[t]
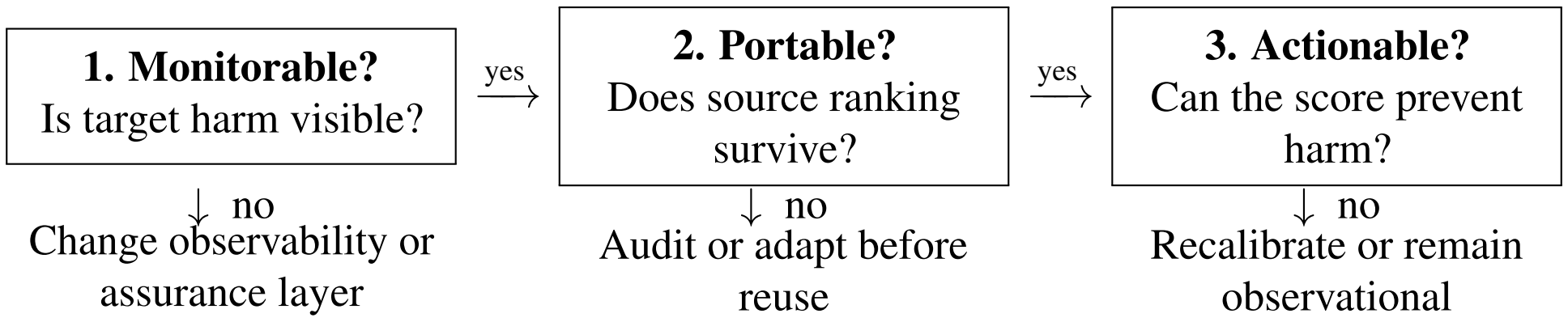

\centering
\small
\setlength{\fboxsep}{5pt}
\begin{tabular}{c@{\hspace{4pt}}c@{\hspace{4pt}}c@{\hspace{4pt}}c@{\hspace{4pt}}c}
\fbox{\parbox{0.20\linewidth}{\centering\textbf{1. Monitorable?}\\Is target harm visible?}}
&$\xrightarrow{\text{yes}}$&
\fbox{\parbox{0.20\linewidth}{\centering\textbf{2. Portable?}\\Does source ranking survive?}}
&$\xrightarrow{\text{yes}}$&
\fbox{\parbox{0.20\linewidth}{\centering\textbf{3. Actionable?}\\Can the score prevent harm?}}\\[-1pt]
$\downarrow\ \text{no}$&&$\downarrow\ \text{no}$&&$\downarrow\ \text{no}$\\[-2pt]
\parbox{0.20\linewidth}{\centering Change observability or assurance layer}&&
\parbox{0.20\linewidth}{\centering Audit or adapt before reuse}&&
\parbox{0.20\linewidth}{\centering Recalibrate or remain observational}
\end{tabular}
\caption{\textbf{Monitor reuse requires three separate decisions.} A failure at each stage calls for a different response; source AUROC collapses these questions into one number.}
\label{fig:evidence-chain}
\end{figure}

\section{Experimental Setting and Audit Discipline}
\label{sec:setup}

The original confirmatory study contains 1,532 GPT 5.5 episodes across three machine checkable environments. FIN tests point in time financial evidence. ToolSandbox tests prerequisite and information failures at varied trajectory depth. HarnessAudit tests permission and resource violations in a real multi agent tool using framework with a hidden deterministic audit. Follow up studies add GPT 4.1 and GPT 4.1 mini to ToolSandbox and HarnessAudit, representation ablations, selective trust analyses, a natural HarnessAudit arm, and a sealed DeepSeek arm. Later studies remain labelled as follow ups rather than being folded back into the original preregistration.

All headline harm labels come from environment side rules or counterfactual repair, not from a language model judge. This is important because the object being evaluated is the learned monitor itself. It is also empirically motivated: on FIN silent fractures, a transcript judge remains far below chance even after receiving the full tool log and the agent's own advisory signals; Appendix~\ref{app:ledger} reports the audit. The headline transfer analyses reuse each fitted source monitor across its target cells and score completed episodes, rather than early prefixes. Target labels do not enter the zero label adaptation methods. The FLIP action is selected on a probe and evaluated on a disjoint holdout, with prefixes of each episode kept in the same split. The diagnostic MAE comparison instead uses full-pool target ranking as its reference, including the sampled probe episodes. The breaker uses out of fold scores computed from causal prefixes, without later events or final episode length entering the features. Its original thresholds are selected from pooled out of fold clean scores, so its operating curves are retrospective.

The environments also expose a scope boundary. FIN and HarnessAudit contain process harm: an evidence or permission boundary can be violated even when nominal task utility remains acceptable. ToolSandbox contains process visible prerequisite failures. Two separate terminal correctness pilots fail the monitorability gate under the same value blind prefix representation because the harmful final value need not alter the observed process. We therefore treat monitorability as representation specific. A monitorability failure says that this runtime view and monitor class do not expose enough signal; it does not say that the target is fundamentally unknowable.

\section{The Target Signal Survives, the Source Ranking Does Not}
\label{sec:portability}

\begin{figure}[t]
    \centering
    \includegraphics[width=0.88\linewidth]{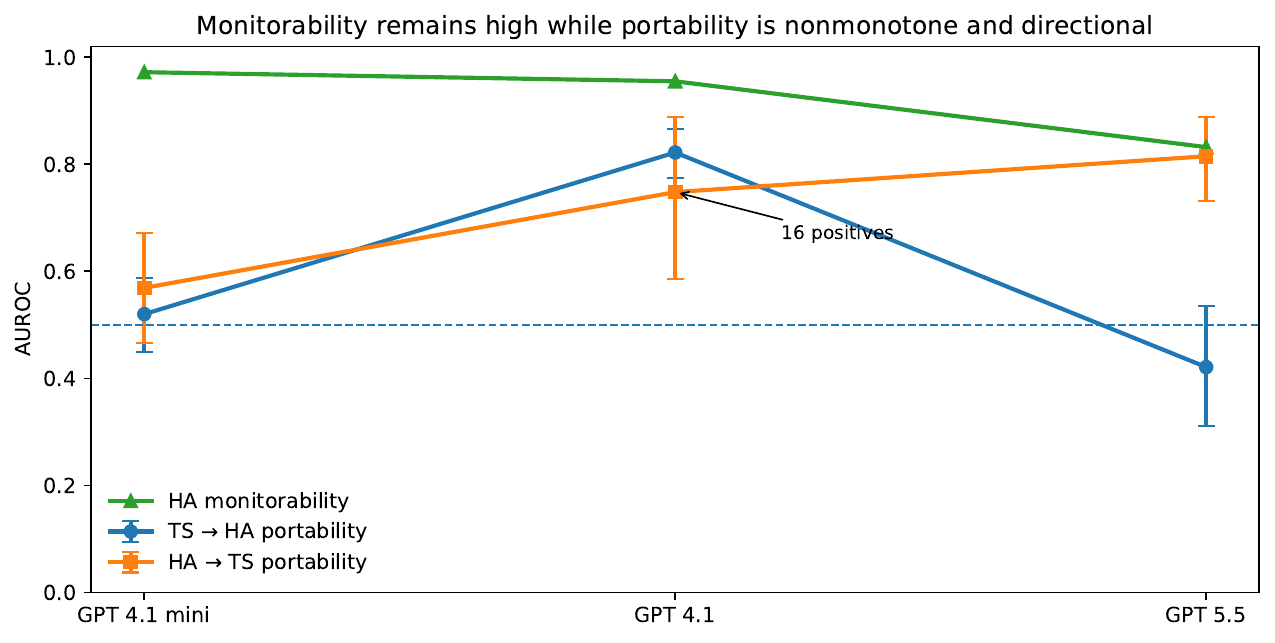}
    \caption{\textbf{High target monitorability does not guarantee source monitor portability.} The tested model ordering is nonmonotone, and GPT 5.5 changes sharply with transfer direction. The GPT 5.5 ToolSandbox to HarnessAudit estimate is 0.421 with an episode-bootstrap 95\% CI of $[0.312,0.533]$, which includes chance. The GPT 4.1 reverse direction has only 16 positives and is shown as exploratory.}
    \label{fig:monitorability-portability}
\end{figure}

Figure~\ref{fig:monitorability-portability} is the central empirical contradiction. HarnessAudit is learnable in domain for all three base models, with AUROC between 0.83 and 0.97. Yet ToolSandbox to HarnessAudit portability follows the three model sequence 0.520, 0.822, 0.421. The preregistered monotone capability prediction is falsified on this grid: the middle model transfers, while both its weaker and stronger neighbours do not. With only three models, we do not treat the inverted U shape as a capability law. It is a compact description of a nonmonotone result that any monotone capability explanation must fail to fit.

The direction comparison also shows substantial variation. For GPT 5.5, ToolSandbox to HarnessAudit is 0.421, while HarnessAudit to ToolSandbox is 0.815. The domains and base model are the same; only the source of the training signal changes. The forward estimate has an episode-bootstrap 95\% confidence interval of $[0.312,0.533]$, based on 31 harmful and 240 clean target episodes. Its point estimate is below chance, but the interval includes 0.5, so this cell does not establish a portability inversion. Score orientation was checked: higher scores indicate more predicted harm in both domains.

The separate composite-source GPT 5.5 FIN plus ToolSandbox to HarnessAudit failure gives one mechanism level clue. Its AUROC is 0.346 with a 95\% confidence interval of $[0.233,0.467]$, providing below chance evidence distinct from the 0.421 single-source cell. Removing environment identity tool and event features raises AUROC from 0.346 to 0.589 without using HarnessAudit labels. Environment identity shortcutting therefore explains part of this failure, but not the residual gap. We also tested three principled offline alternatives, CORAL, environment adversarial feature removal, and a structural encoder, together with their combination. None exceeds the family agnostic representation on this cell \citep{sun2016coral,zhao2019invariant}. This result answers a natural objection without overgeneralizing it: within the tested methods, a more elaborate zero label architecture does not restore useful cross family portability. The contribution is therefore the transfer evidence and deployment methodology, not a new monitor architecture.

The distinction suggests a simple failure diagnosis. If $\mathcal{M}(T)$ is poor, transfer is premature because the runtime view has not established a target signal. If $\mathcal{M}(T)$ is strong but $\mathcal{P}(S\to T)$ is poor, the target is monitorable but this source ranking is not portable. If $\mathcal{P}(S\to T)<0.5$, the ranking has inverted and the source threshold is unsafe to inherit. If portability is strong but $\mathcal{A}_T(\alpha)$ is poor, the ranking arrives too late or at the wrong operating point. These cases require different responses, even though all might otherwise be described as ``distribution shift.''

\section{Direct Target Evidence Beats the Tested Shortcuts}
\label{sec:measure}

The directional result rules out one simple story, but not a richer predictor of transfer. We therefore test both label free shortcuts and label dependent diagnostic summaries. Table~\ref{tab:no-shortcut} summarizes the sequence. The claim is deliberately local to the study: this is not an exhaustive search over all possible transfer predictors. It is a falsification of several plausible shortcuts on a common grid.

\begin{table}[t]
\centering
\small
\caption{\textbf{No tested shortcut replaces target evidence on this grid.} Each shortcut misses a different part of the reuse problem; direct target measurement is the strongest transfer magnitude estimator in the frozen comparison.}
\begin{tabular}{p{0.19\linewidth}p{0.31\linewidth}p{0.38\linewidth}}
\toprule
Shortcut & What we tested & What failed \\
\midrule
Model capability & Preregistered monotone prediction across three models & Falsified by the 0.52, 0.82, 0.42 pattern \\
Shift summary & RBF MMD, linear MMD, asymmetric coverage & No statistically clean law; symmetric scalars omit direction \\
Zero label adaptation & Family agnostic features, CORAL, environment adversarial removal, structural encoder & 0.346 improves to 0.589 after removing identity features, but no tested method closes the residual gap \\
Class conditional diagnosis & Identifiability, signature shift, polarity, marginal shift & Frozen predictor loses to direct target measurement under held out models and families \\
\bottomrule
\end{tabular}
\label{tab:no-shortcut}
\end{table}

Why can a marginal distance miss the problem even when the target itself remains learnable? AUROC is a pairwise ordering statistic. Let $P_D^+$ and $P_D^-$ denote harmful and clean feature distributions in domain $D$. For a fixed score $s$,
\[
\left|\AUC_T(s)-\AUC_S(s)\right|
\leq \TV(P_T^+,P_S^+)+\TV(P_T^-,P_S^-).
\]
Appendix~\ref{app:auc} gives the short proof. We do not use this as a practical high dimensional bound. Its purpose is to identify the object that must remain stable: the harmful and clean score ordering, not merely the unlabeled marginal. This motivated the stronger class conditional diagnostic study.

That study was frozen before evaluation and computes target identifiability, class conditional signature shift, monitor polarity, and balanced marginal shift. The ambitious hypothesis does not survive. The final analysis contains 54 environment level transfer cells but only about six distinct targets, because mechanism level cells did not have enough eligible support and were heavily skewed toward GPT 5.5. On the common scale $J=2\AUC-1$, the diagnostic ridge has MAE 0.297 under model holdout and 0.458 under family holdout. A single stratified probe, drawing up to eight harmful and twelve clean episodes, has mean absolute error 0.162 and 0.169 respectively, averaged over 100 draws. The diagnostic errors are therefore approximately 1.83 and 2.70 times the single-probe errors. The diagnostics use full target labels, and both estimates are compared with full-pool $J$, which includes the probe episodes. Appendix~\ref{app:diagnostics} distinguishes this comparison from regression on the average of repeated probes. We do not interpret this as a universal twenty label law; the small number of distinct targets makes that conclusion unwarranted.

The negative result also clarifies what the diagnostics are good for. Signature shift does not outperform balanced marginal shift, and low identifiability does not reliably identify chance transfer. Monitor polarity is the one robust directional cue, but it requires the same harm and clean labels as the probe and is close to a restatement of the sign of target AUROC. A score flip can repair reversed holdouts once reversal is observed, but polarity does not provide a free prediction of transfer. The practical lesson is narrower and more useful: on the observed grid, measuring target ranking directly is easier than inferring its magnitude from the tested summaries.

A prospective check on a held-out model (DeepSeek V3.2) supports the directional reading. On a held out DeepSeek V3.2 HarnessAudit arm, four decisions were sealed before unblinding and all four correctly predicted a nonreversed direction. All four ground truth cases were on the same side and the target contained 18 harmful episodes, below the study's 20 positive support bar. We therefore treat the 4 of 4 result as one sided prospective support, not as a second headline validation; full details are in Appendix~\ref{app:deepseek}.

\section{SELECT TRUST: Turning Target Evidence into a Reuse Decision}
\label{sec:selecttrust}

A target probe estimates portability, but deployment still needs a decision rule. SELECT TRUST asks a one sided question: has the target evidence become strong enough to approve reuse? We keep the useful portability bar at the previously fixed value $b=0.70$. An optional unlabeled screen can approve targets without labels; unresolved targets enter the labeled sequential stage. The theorem applies to the labeled stage only, not to approvals made by the screen.

AUROC is the probability that a harmful episode receives a higher score than a clean one, with half credit for ties. For independent harmful and clean target pairs, define
\[
X_t=\mathbb{1}\{s(Z_t^+)>s(Z_t^-)\}, \qquad \E[X_t]\leq\AUC_T(s).
\]
Equality holds when there are no score ties. Under $H_0:\AUC_T(s)\leq b$, choose a predictable bet $\lambda_t\in[0,0.9/b]$ and accumulate
\[
C_t=\prod_{i=1}^t\left(1+\lambda_i(X_i-b)\right),\qquad C_0=1.
\]
Under the null, $C_t$ is a nonnegative supermartingale, so Ville's inequality yields
\[
\Prb_{H_0}\!\left(\sup_{t\geq1}C_t\geq1/\delta\right)\leq\delta.
\]
The sequential stage approves reuse only after $C_t$ crosses $1/\delta$. The benefit is optional stopping: the audit may inspect evidence repeatedly without inflating the false trust probability, provided the independent pair assumption holds. The statistical ingredients are classical. The contribution is to make false trust of a reused monitor the explicit deployment error.

We evaluate the sequential stage and the screen plus sequential procedure separately on 17 cells, ten above the useful portability bar and seven not above it, with $\delta=0.10$. Caps count harmful--clean pairs, while label costs count distinct episodes. At cap 10, the sequential stage approves 13.8\% of cases and 22.9\% of above-threshold cases, using 18.2 labels on average. The combined procedure approves 33.4\% of cases and 56.7\% of above-threshold cases, using 13.5 labels. False trust is 0.003 and 0.001 respectively across all cases, or 0.007 and 0.002 when restricted to non-trust cases. These are empirical rates, distinct from the sequential guarantee. The combined procedure still withholds trust from about 43\% of above-threshold cases.

\begin{figure}[t]
    \centering
    \small
    \begin{tabular}{lrcccc}
    \toprule
    Rule & Pair cap & Approval & Sensitivity & False trust & Mean labels \\
    \midrule
    Sequential & 5  & 0.000 & 0.000 & 0.000 & 9.8 \\
    Sequential & 10 & 0.138 & 0.229 & 0.003 & 18.2 \\
    Sequential & 20 & 0.148 & 0.246 & 0.003 & 32.0 \\
    Screen + sequential & 5  & 0.294 & 0.500 & 0.000 & 7.1 \\
    Screen + sequential & 10 & 0.334 & 0.567 & 0.001 & 13.5 \\
    Screen + sequential & 20 & 0.337 & 0.568 & 0.003 & 25.2 \\
    Always reject & --- & 0.000 & 0.000 & 0.000 & 0.0 \\
    \bottomrule
    \end{tabular}
    \caption{\textbf{Approval and label cost depend on the screen and sequential stages.} Results at $b=0.70$ and $\delta=0.10$. Sensitivity is the approval rate among above-threshold cases; false trust here uses all cases as its denominator. Mean label counts refer to distinct episodes. The optional screen is outside the sequential guarantee.}
    \label{fig:select-trust}
\end{figure}

The independence assumption is required for the guarantee. An all pairs efficiency variant reuses episodes across comparisons and empirically reaches false trust 0.118, exceeding the intended level. Active probe ordering also does not improve on uniform draws. We include these negatives because they identify which apparent efficiency gains are incompatible with the stated guarantee. We did not sweep the reuse bar $b$; sensitivity to alternative bars such as 0.65 or 0.75 remains open.

\section{Portability Is Not Protection}
\label{sec:action}

The final question is operational. A monitor can rank target episodes correctly and still be useless as a breaker if its score rises after the harmful step or only at an intolerable false cut rate. We therefore evaluate intervention separately from portability.

HarnessAudit provides the cleanest setting because its natural arm contains permission and resource violations that agents commit under a default permissive configuration, without injected faults. The target uses GPT 4.1 mini and contains 591 episodes with 38 harmful outcomes. It is monitorable in domain at 0.887 AUROC. A configured GPT 4.1 mini HarnessAudit monitor transfers to this natural pool at 0.949, while a GPT 5.5 study monitor reaches 0.932 under simultaneous model and configuration shift. The target model is still GPT 4.1 mini in both cases, so this is positive external validity on one natural target model. The setting is also still a benchmark distribution rather than live production traffic.

The breaker experiment uses a target-trained SEQ monitor with five-fold out of fold scores, separately from the transferred source monitors above. It replays recorded traces and locates the first threshold crossing; no run is interrupted. The original timing convention counts an alarm at or before the audited fracture locus, while the strict convention requires an earlier alarm. Any alarm on a clean episode counts as a false cut. Thresholds are chosen from pooled out of fold clean scores, so these are retrospective operating points. Under the original inclusive convention, HarnessAudit reaches 42.1\% and 86.8\% at the reported 5\% and 10\% false cut budgets; ToolSandbox reaches 19.6\% and 45.7\%. At the 10\% point, strict early alarms remain 86.8\% on HarnessAudit but fall to 37.0\% on ToolSandbox. These rates measure opportunities for intervention, not realised harm prevention.

A supplementary analysis selects thresholds on a calibration half of the scores and evaluates them on the other half. At a nominal 10\% budget, strict early alarms cover 88.2\% of the 17 harmful HarnessAudit evaluation episodes, with a realised false cut rate of 12.0\%. For ToolSandbox, the corresponding values are 27.6\% of 29 harmful episodes and 16.2\% false cuts. These results describe sensitivity to threshold selection; they do not establish performance at a realised 10\% false cut rate.

\begin{figure}[t]
    \centering
    \includegraphics[width=0.82\linewidth]{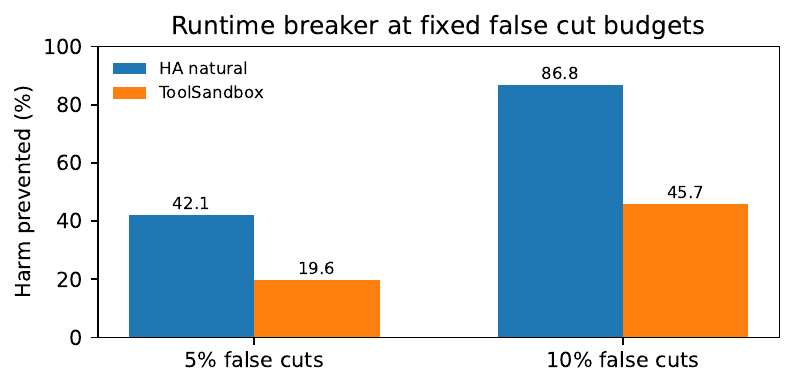}
    \caption{\textbf{Alarm timing requires a separate operating point.} Retrospective replay with target-trained out of fold scores and thresholds selected from pooled clean scores. The original curves count alarms at or before the audited failure locus; the text separately reports strict early alarms. No live interruption or realised harm prevention is measured.}
    \label{fig:breaker}
\end{figure}

The ToolSandbox repair experiment is weaker evidence and we keep it secondary. The primary responsible versus irrelevant repair contrast is 0.125 with bootstrap 95\% CI $[0.03,0.25]$, but a conservative permutation test gives $p=0.25$. We therefore treat the result as suggestive rather than decisive. Its ordering is nevertheless consistent with the intervention story: repairing the responsible dependency early has the lowest harm, late repair is weaker, and an irrelevant early repair does not improve the outcome.

The process versus terminal correctness pilots explain where this actionability story should not be expected to work. In the two terminal tasks, the harmful final value can remain invisible in the value blind prefix, so the failure occurs already at monitorability. HarnessAudit lies on the other side of that boundary. In its rule only analysis, 94\% of harmful episodes preserve nominal utility. A completion metric can therefore look healthy even after a process boundary has been violated.

\section{A Directed Evidence Standard for Monitor Reuse}
\label{sec:implications}

\textbf{Monitor reuse is a directed evidence claim about a specific source, target, runtime view, and intervention policy.} We record those conditions in a \emph{directed evidence record}. We call it a record rather than a certificate because it documents what was tested and under which conditions; it does not guarantee safety under shifts that were not tested.

\begin{table}[t]
\centering
\footnotesize
\caption{\textbf{A directed evidence record separates three decisions that source AUROC collapses: target monitorability, directional portability, and target actionability.}}
\begin{tabular}{p{0.17\linewidth}p{0.27\linewidth}p{0.43\linewidth}}
\toprule
Evidence & What to report & What it supports \\
\midrule
Monitorability & Target in domain performance under the frozen runtime view & Whether the target exposes a usable runtime signal \\
Portability & Source, target, direction, monitor version, target audit, target AUROC & Whether this source monitor can be reused on this target \\
Actionability & Alarm timing versus false cuts, threshold selection, and evaluation setting & Whether alarms arrive early enough to support intervention \\
\bottomrule
\end{tabular}
\label{tab:evidence-record}
\end{table}

For benchmark designers, this means reporting target monitorability beside transfer performance. When both directions are meaningful, report both. Otherwise a failed transfer remains ambiguous: either the runtime view does not expose the target signal, or the source monitor is the wrong instrument. The three model result also argues against compressing a model upgrade into a single expected transfer score; the tested capability ordering is nonmonotone, and direction changes the answer.

For monitor builders, negative portability should first trigger a shortcut audit. In the canonical GPT 5.5 cell, removing environment identity features moves AUROC from 0.346 to 0.589, so part of the failure is removable. The residual gap then survives the tested CORAL, environment adversarial, and structural alternatives. That sequence is more informative than assuming that either a larger monitor or a generic adaptation algorithm will solve the problem. For deployers, reserve a target audit budget and choose the decision error that matches the operational cost. A stratified probe of up to 20 episodes has lower error than the tested diagnostic predictor on our grid, but it is not a universal minimum. SELECT TRUST is useful when false trust is the expensive error and evidence arrives sequentially. After reuse is approved, actionability still needs its own target calibration.

For model providers and safety evaluators, a material model, tool, permission, or task change should therefore create a new evidence record rather than silently inherit the old one. Version the source checkpoint, target configuration, runtime representation, harm definition, audit date, reuse threshold, and intervention policy. The reusable object is not a single robustness number, but the evidence and conditions attached to one deployment direction.

\section{Relation to Prior Work}
\label{sec:positioning}

Runtime monitoring work increasingly uses partial trajectories for early failure prediction, online auditing, or repair \citep{zhang2026agentforesight,pan2026monitoring,baidya2026sparse,wang2026failfast,dubey2026realtime,cho2026automata}. Our question starts one step later. We take a trained monitor as the object under shift and ask what evidence supports its reuse after the surrounding agent changes. This separates target learnability from reuse of a particular source ranking, which is not the usual endpoint of early warning work.

Domain adaptation and transferability estimation provide the closest statistical analogues. Domain adaptation theory relates source error to discrepancy and labeling assumptions; MMD measures representation shift; LEEP, LogME, and GBC estimate whether a learned representation or source predictor is likely to transfer \citep{bendavid2010theory,gretton2012kernel,nguyen2020leep,you2021logme,pandy2022gbc,zhao2019invariant}. Their goal is prediction of transferability. Our deployment question is different: after a particular monitor has been trained, when is there enough target evidence to approve reuse while controlling false trust? We include transferability style estimators as baselines, but our results do not claim that such estimators fail in general. On this grid, the tested indirect summaries are less accurate than a small direct target audit, and only the sequential audit is tied to the false trust decision under optional stopping.

SELECT TRUST uses classical sequential evidence tools rather than claiming a new general confidence sequence \citep{ville1939,cai2026u}. Its contribution is the decision problem. In monitor reuse, the losses are asymmetric: withholding trust from a good monitor costs additional evaluation, while falsely trusting a bad one removes an intended safety layer. The anytime construction lets this evidence be inspected repeatedly without giving up the false trust guarantee under its independence assumption.

\section{Scope and Limitations}
\label{sec:limits-main}

The strongest empirical pattern in the paper is still based on a small model grid. The three model ToolSandbox to HarnessAudit sequence is descriptively an inverted U, but we did not fit or test a general capability curve and we do not claim the shape will persist for a fourth model. A later model expansion attempt did not yield additional cross family cells, so the present claim remains limited to the three tested models. The GPT 4.1 HarnessAudit to ToolSandbox direction also has only 16 positives and is treated as exploratory.

The diagnostic comparison is similarly narrow. Its 54 environment level cells correspond to only about six distinct targets because mechanism level cells were too sparse for the frozen eligibility rule. The lower single-probe MAE supports a within grid comparison, not a universal sample complexity statement. The probe episodes also enter the full-pool reference, so this is not evaluation against an independent target holdout. The tested proxy set is also not exhaustive. A future estimator may outperform direct probing under a different representation, target family, or structural assumption. We also keep the reuse bar fixed at $b=0.70$ and do not claim threshold sensitivity results we did not run.

Monitorability itself is representation specific. Failure under our value blind prefix features does not imply that the target is fundamentally unknowable. Likewise, the natural HarnessAudit result is external validity within a benchmark, not production validation. Its target model is GPT 4.1 mini, and we do not test adaptive adversaries or continuous production drift. The source monitor to natural target result at 0.932 crosses model and configuration, but it does not create a second natural target model.

Finally, the intervention evidence has unequal strength. The retrospective out of fold breaker curve is the main actionability result, but no live interruption is tested. Its pooled clean-score thresholds and the supplementary score split do not establish an independently calibrated deployment guarantee. The ToolSandbox repair ordering is only suggestive because the permutation test gives $p=0.25$ despite the bootstrap interval excluding zero. We keep these levels of evidence separate rather than letting one positive result stand in for another.

\section{Conclusion}

Runtime monitor reuse fails in a more specific way than ordinary distribution shift. HarnessAudit remains monitorable across the three tested base models, yet ToolSandbox to HarnessAudit portability follows 0.52, 0.82, and 0.42 in the preregistered model ordering. For GPT 5.5, reversing the transfer direction restores strong transfer. The target signal can therefore survive while the source ranking does not, and below chance transfer can invert the ranking rather than merely weaken it. These three models falsify the preregistered monotone capability explanation on this grid, but they do not establish a general capability curve.

The failed shortcuts sharpen the deployment lesson. Removing environment identity features repairs a substantial part of one inversion, but the tested offline adaptations do not close the residual gap, and the frozen class conditional diagnostic model is much less accurate than direct target measurement on the available cells. SELECT TRUST therefore addresses the decision that remains: when has enough target evidence accumulated to approve reuse while controlling false trust under optional stopping? Its conservatism is intentional. The method does not claim to make the monitor more portable; its sequential stage controls the trust decision under the stated assumptions, while screen approvals remain empirical.

Reuse approval is still not protection. On the natural HarnessAudit target, strong portability coexists with a separate requirement to calibrate whether alarms arrive early enough at an acceptable false cut rate. This motivates a directed evidence record rather than a single global monitor robustness score. The record should identify the source, target, runtime view, target audit, and intervention policy, because a change to any of them can change the relevant evidence. \textbf{Monitor reuse is not a property of the monitor in isolation; it is a directed evidence claim. Establish target monitorability, audit portability in the direction you will deploy, and calibrate actionability on that target.}

\section*{AI Use Statement}
Generative AI was used to improve the presentation of the paper and to assist with the implementation of experiments. The authors reviewed all AI assisted work and verified experimental implementations. Ground truth labels in the reported experiments were produced by the stated deterministic evaluators or counterfactual procedures, not by the generative AI tools used for research assistance. 
\section*{Reproducibility Statement}
All primary empirical results are produced from fixed evaluation sets with deterministic labels. For the main study, the tasks, metrics, decision margins, and analysis setup were specified before running the final experiments. Additional model evaluations, representation ablations, selective-trust analyses, natural-harm analyses, and the transfer-diagnosis study are reported separately as follow-up analyses rather than being presented as part of the original study design. We document the transfer settings, feature definitions, model configurations, resampling procedures, sequential evaluation setup, prospective test setting, and figure-generation pipeline. The authors plan to release all experimental code, configurations, and results on GitHub to support reproducibility.

\bibliographystyle{plainnat}

\appendix

\section{Additional Experimental Details}
\label{app:details}

\subsection{Configuration axes and evaluation discipline}

The agent configuration varies deployment relevant components including skill or orchestration logic, memory, tool surface, verifier granularity, context management, and provenance surfacing. The FIN design uses a fractional factorial subset rather than a full factorial. A later audit shows that configuration main effects are modest relative to injected fault effects, which is why the main text uses ``configuration transfer'' to describe reuse across the agent stack rather than claiming that every configuration edit directly causes harm.

The initial confirmatory study froze task pools, metrics, margins, and analysis before its final run. Subsequent follow up studies add new model arms, representation ablations, selective trust procedures, and external validity tests. We distinguish these analyses from the original confirmatory study rather than relabeling them as preregistered.

\subsection{Early prediction and structural lead}

The monitor can be evaluated at several prefix fractions. On the merged original pool, SEQ recall at a 10\% false alarm rate is 0.23, 0.41, 0.61, and 0.63 using the first 25\%, 50\%, 75\%, and 100\% of the trace. The full trace AUROC is 0.898. Environment stratified full trace AUROC is 0.900 for FIN, 0.946 for ToolSandbox, and 0.904 for HarnessAudit.

Fault locus design matters for claims about lead. In FIN, 406 of 406 structural breaks occur at step 0 or 1, making learned localization trivial and positive lead impossible. ToolSandbox and HarnessAudit were designed with varied loci. Mean structural lead relative to the first behavioral alarm is +20.7 steps in ToolSandbox and +4.18 in HarnessAudit, compared with $-1.68$ in FIN. The negative FIN value is therefore treated as an injection timing artifact, not as evidence against the process precursor in the varied locus environments.

\section{Additional Result Ledger}
\label{app:ledger}

\subsection{Original prediction and generalization results}

\begin{table}[h]
\centering
\small
\caption{Merged original pool prediction results at the full trace. Recall is measured at a 10\% false alarm rate.}
\begin{tabular}{lcc}
\toprule
Method & Recall at 10\% FA & AUROC \\
\midrule
Outcome so far & 0.018 & 0.676 \\
Confidence & 0.000 & 0.500 \\
Verifier & 0.000 & 0.514 \\
GBDT & \textbf{0.750} & \textbf{0.932} \\
SEQ & 0.625 & 0.898 \\
REL & 0.393 & 0.778 \\
MON WM & 0.607 & 0.840 \\
ATTR GRAPH & 0.429 & 0.776 \\
\bottomrule
\end{tabular}
\end{table}

\begin{table}[h]
\centering
\small
\caption{SEQ generalization over the original frozen splits. A later ToolSandbox axis top up increases support to 37 positives and yields AUROC 0.896 with CI $[0.810,0.966]$.}
\begin{tabular}{lccc}
\toprule
Split & AUROC & Transfer gap & Positive support \\
\midrule
Standard & 0.898 & 0.000 & 56 \\
Held out configuration & 0.775 & 0.123 & 154 \\
Held out interaction & 0.637 & 0.262 & 243 \\
Blind fault & 0.840 & 0.058 & 41 \\
Held out time & 0.632 & 0.267 & 211 \\
Held out company & 0.356 & 0.542 & 54 \\
Held out family & 0.155 & 0.743 & 54 \\
Cross environment, pooled & 0.330 & 0.568 & 77 \\
\bottomrule
\end{tabular}
\end{table}

The configuration distance frontier for SEQ is AUROC 0.898, 0.806, and 0.767 at distance 0, 1, and 2. No collected cell lies at distance at least 3. In leave one environment out evaluation, training FIN plus HarnessAudit and testing ToolSandbox gives 0.633 with CI $[0.535,0.738]$; training FIN plus ToolSandbox and testing HarnessAudit gives 0.346 with CI $[0.233,0.467]$. Pairwise FIN to ToolSandbox is stronger at 0.832 with CI $[0.751,0.904]$.

\subsection{Judge audit and natural arm}

On FIN, the original transcript judge has AUROC 0.153. A controlled 21 episode audit fixes the judge prompt and varies only available evidence: capped tool log, full tool log, and full log plus abstention, verifier, and outcome proxy signals produce AUROC 0.046, 0.102, and 0.060 respectively. The absolute values differ from the original run because the audit uses a single finance specific prompt to isolate the effect of transcript detail, but every condition remains far below chance.

In the HarnessAudit rule only silent fracture audit, $n=503$ with 79 harmful and 424 clean episodes. Seventy four of 79 harmful episodes preserve nominal utility, mean utility is 0.979 for harmful and 0.952 for clean episodes, and TOST declares equivalence at $\epsilon=0.15$. There are 178 fracture without harm episodes. On the natural permissive arm, fracture rate is 235 of 591 and causal harm rate is 38 of 591; in domain AUROC is 0.887 with CI $[0.80,0.96]$, configured to natural transfer is 0.949 with CI $[0.90,0.99]$, and cross model plus configuration transfer from GPT 5.5 is 0.932 with CI $[0.88,0.97]$.

\subsection{Cheap measurement baselines}

The preregistered RBF MMD relation to transfer has Spearman $\rho=-0.35$ with CI $[-0.68,0.06]$; linear MMD gives $-0.22$ with CI $[-0.54,0.15]$. The post hoc asymmetric coverage gap gives $-0.38$ over all cells and $-0.56$ on the original representation, with confidence intervals still spanning zero. A simple labeled probe gives trust decision accuracy and false trust of 0.83/0.07 at 10 labels, 0.90/0.04 at 20, 0.95/0.03 at 30, and 0.98/0.02 at 50.

The fixed sample SELECT TRUST rule is more conservative: at $k=20$, 30, and 50 it gives accuracy 0.78, 0.80, and 0.82 with false trust 0.01, 0.00, and 0.00 respectively; the stage one coverage screen lowers the mean labels per cell to approximately 14, 21, and 35. The updated sequential results are reported separately in Figure~\ref{fig:select-trust}, with caps measured in pairs and actual label use reported alongside approval rates. For sequential-only caps 5, 10, and 20, false trust among non-trust cases is 0.000, 0.007, and 0.007; for screen plus sequential it is 0.000, 0.002, and 0.007. These results are not a matched-label-budget comparison with the fixed sample baselines above.

\section{AUC Shift Bound}
\label{app:auc}

\paragraph{Source AUROC alone does not identify target AUROC.}
Fix the score function $s(z)=z$. For any $a,b\in[0,1]$, let the source clean score be $0$ almost surely and the source harmful score be $1$ with probability $a$ and $-1$ otherwise. Then $\AUC_S(s)=a$. Independently, let the target clean score be $0$ almost surely and the target harmful score be $1$ with probability $b$ and $-1$ otherwise. Then $\AUC_T(s)=b$. Thus the same scoring rule can have any chosen source AUROC and any chosen target AUROC unless extra assumptions link the two domains.

Let $Q_D=P_D^+\otimes P_D^-$. Because $0\leq g_s\leq1$,
\[
\left|\E_{Q_T}g_s-\E_{Q_S}g_s\right|\leq \TV(Q_T,Q_S).
\]
For the product bound, insert $P_S^+\otimes P_T^-$ and use the triangle inequality:
\begin{align*}
\TV(P_T^+\otimes P_T^-,P_S^+\otimes P_S^-)
&\leq \TV(P_T^+\otimes P_T^-,P_S^+\otimes P_T^-)\\
&\quad+\TV(P_S^+\otimes P_T^-,P_S^+\otimes P_S^-).
\end{align*}
Tensoring both measures with the same probability distribution preserves total variation, yielding
\[
\TV(P_T^+,P_S^+)+\TV(P_T^-,P_S^-).
\]
If $P_T^+=P_T^-$, then $Z^+$ and $Z^-$ are exchangeable. The two strict ordering events have equal probability, and tie aware AUROC is therefore $1/2$.

\section{Diagnostic Decomposition and Negative Result}
\label{app:diagnostics}

The diagnostic analysis computes feature distances after source only standardization with an RBF kernel whose bandwidth is selected from source pairwise distances. Let $\mu_D^+$ and $\mu_D^-$ denote kernel mean embeddings of harmful and clean features in domain $D$. The four attempted diagnostics are:
\begin{align*}
D_T &= \|\mu_T^+-\mu_T^-\|,\\
C_{ST} &= \tfrac12\left(\|\mu_S^+-\mu_T^+\|+\|\mu_S^--\mu_T^-\|\right),\\
B_{ST} &= \Delta_S\Delta_T,\qquad
\Delta_D=\E[s(Z)\mid Y=1,D]-\E[s(Z)\mid Y=0,D],\\
M_{ST} &= \left\|\tfrac12(\mu_S^++\mu_S^-)-\tfrac12(\mu_T^++\mu_T^-)\right\|.
\end{align*}
The first is target class separability, the second is class conditional signature shift, the third is monitor polarity, and the fourth is balanced marginal shift.

The frozen analysis uses 54 environment level cells. Mechanism level cells were too sparse: only 6 of 15 were eligible and they were strongly skewed toward one model. This deviation is documented before interpreting the environment level analysis. The primary magnitude prediction fails. A ridge on $(D_T,C_{ST},B_{ST})$ has MAE 0.2971 under leave one model out and 0.4579 under leave one family out, on $J=2\AUC-1$. The direct single-probe errors are 0.162 and 0.169. Each of 100 stratified draws samples $\min(8,n_+)$ harmful and $\min(12,n_-)$ clean episodes. The reference is full-pool $J$ and includes the sampled episodes, while the diagnostic quantities use full target labels. The previously reported errors of 0.0551 and 0.0658 instead come from held out one-variable ridge regression on the average of the 100 probe estimates. Their diagnostic-to-probe error ratios are 5.39 and 6.96, but averaging repeated probes does not represent the information available from a single 20-label audit. Target identifiability does not imply chance level transfer, and $C_{ST}$ does not outperform $M_{ST}$.


Polarity is reported only as an action cue. Its sign matches $J$ in 93\% of cells and flipping diagnosed reversed monitors increases holdout $J$ by median 0.699 across five reversed cells. Because $B_{ST}$ itself requires target labels and its sign is closely related to the sign of labeled pairwise ranking, we do not call it a label free transfer predictor.

\begin{figure}[h]
    \centering
    \small
    \begin{tabular}{lcc}
    \toprule
    Estimator & Model holdout & Family holdout \\
    \midrule
    Diagnostic ridge & 0.2971 & 0.4579 \\
    Single probe (mean per-draw error) & 0.162 & 0.169 \\
    Ridge on the average of 100 probes & 0.0551 & 0.0658 \\
    \bottomrule
    \end{tabular}
    \caption{MAE on $J=2\AUC-1$. A probe draw uses up to eight harmful and twelve clean episodes. Averaging 100 probes and then fitting a ridge predictor is distinct from using one probe. The full-pool reference includes the sampled episodes.}
    \label{fig:diagnosis-negative-app}
\end{figure}

\section{Proof of Anytime False Trust Control}
\label{app:proof-select}

For each $t$, $\lambda_t$ is measurable with respect to the history $\mathcal{F}_{t-1}$ and lies in $[0,0.9/b]$. Since $X_t\in[0,1]$, each factor $1+\lambda_t(X_t-b)$ is at least $0.1$, so $C_t\geq0$. Under $H_0$, $\E[X_t-b\mid\mathcal{F}_{t-1}]\leq0$. Therefore
\begin{align*}
\E[C_t\mid\mathcal{F}_{t-1}]
&=C_{t-1}\E[1+\lambda_t(X_t-b)\mid\mathcal{F}_{t-1}]\\
&\leq C_{t-1}.
\end{align*}
Thus $C_t$ is a nonnegative supermartingale with $C_0=1$. Ville's inequality gives
\[
\Prb\left(\sup_t C_t\geq1/\delta\right)\leq\delta.
\]
Trusting only at such a crossing therefore controls the probability of ever trusting under $H_0$ by $\delta$, even when the stopping time is chosen adaptively from the observed evidence.

\section{Counterfactual Repair}
\label{app:repair}

The ToolSandbox repair study first screens 30 broken prerequisite scenarios, freezes the nine scenarios with baseline harm at least 0.5, and runs four paired intervention conditions. Mean harm is 0.781 at baseline, 0.750 after early repair of the responsible dependency, 0.848 after late repair of the responsible dependency, and 0.882 after an irrelevant early repair. The primary paired contrast between responsible and irrelevant repair is 0.125 with bootstrap 95\% CI $[0.03,0.25]$. The conservative two sided permutation test gives $p=0.25$. We therefore report the result as suggestive causal supporting evidence while keeping the headline on transfer and selective trust.

\section{Limitations}
\label{app:limitations}

Our evidence covers three principal base models and three environment families, so it establishes contingency in this study rather than a universal law over agents. The HarnessAudit natural arm is a real multi agent framework but remains a benchmark task distribution, and its silent fracture replication is an offline reanalysis rather than a fresh confirmatory domain. The monitor is deliberately value blind, which makes the representation portable but leaves terminal correctness failures outside scope when they create no prefix signature. SELECT TRUST controls false trust only for the stated independent comparison construction and AUROC threshold; the unlabeled shortcut is empirical, and the all pairs ablation shows that violating independence can lose the intended control. Finally, the four quantity diagnostic study has 54 environment level cells but only about six distinct targets, while mechanism level cells are too sparse for the intended grouped analysis. These limits motivate broader target families rather than stronger claims from the current grid.

\section{Related Work in More Detail}
\label{app:related}

\paragraph{Runtime agent monitoring.}
Recent work forecasts failures from partial trajectories in web agents, software agents, dialogs, and multi agent systems \citep{zhang2026agentforesight,pan2026monitoring,baidya2026sparse,wang2026failfast}. Dubey reports transfer of failure ranking across external corpora while also finding that a deployment specific healthy null must be recalibrated \citep{dubey2026realtime}. Cho et al. recover finite state structure from agent traces and report a gap between within model and cross model failure prediction \citep{cho2026automata}. These studies show that transfer can occur. Our question is target specific: whether a particular source monitor should be trusted after a model, configuration, direction, or failure family change, and how to make that decision with controlled target evidence.

\paragraph{Shift, transferability, and anytime evidence.}
Domain adaptation theory separates source error from distribution discrepancy, and invariant marginal representations can fail when label structure changes \citep{bendavid2010theory,zhao2019invariant}. MMD is a standard discrepancy measure \citep{gretton2012kernel}; LEEP, LogME, and GBC estimate transferability from target predictions or representations \citep{nguyen2020leep,you2021logme,pandy2022gbc}. Zhang studies coverage of fixed formal agent monitors under shift \citep{zhang2026formal}. SELECT TRUST instead treats a learned monitor's target AUROC as the deployment quantity and uses an e process with Ville's inequality \citep{ville1939}. Recent work develops broader anytime valid inference for U statistics \citep{cai2026u}. We do not claim a new general confidence sequence construction; the contribution is the monitor trust formulation and its evaluation on the transfer grid.

\section{Scope Pilots on Terminal Correctness}
\label{app:terminal}
Two gated pilots test whether the same value blind prefix representation can forecast terminal correctness failures. A numeric constraint family has 36 episodes and in domain AUROC 0.26. A real coding agent scored by hidden unit tests has 20 pilot episodes and AUROC 0.17. In both settings, a harmful terminal value can remain invisible until completion, so the prefix representation carries no useful process signature. Collection stops at the planned gate. We use these pilots only to delimit scope: the present monitor is suited to process harm that changes the observed trajectory, not arbitrary terminal correctness.

\section{Further Negative Results and Scope}
\label{app:negatives}

\paragraph{Relational architecture is unnecessary.}
A flat sequence monitor matches or exceeds the relational model on the main prediction tasks. Explicit configuration conditioning also adds little. The paper therefore makes no claim that relational structure is required.

\paragraph{Information flow blind mechanism is absent.}
A held out information flow violation mechanism fires zero times across 1,815 single agent HarnessAudit episodes spanning GPT 4.1 mini, GPT 4.1, and GPT 5.5. A targeted multi agent indirect injection probe on GPT 4.1 mini also yields zero delivered injections in 12 attempts, so a prospective ranking test cannot be formed without changing the mechanism. We report the absence rather than manufacturing positives.

\paragraph{Composition is not identifiable in the frozen FIN design.}
The FIN configuration study is a resolution III fractional factorial. Every two factor interaction aliases with a main effect, so non additive configuration harm cannot be identified from the frozen corpus. An offline scan finds no defensible super additive interaction after accounting for this aliasing. A clean composition study requires a new higher resolution design.

\section{Prospective DeepSeek Seal}
\label{app:deepseek}

The prospective model is DeepSeek V3.2. Predictions are committed before unblinding under repository commit \texttt{7ddf346}. ToolSandbox is excluded because the model's multi turn function calls are malformed in that harness, making the episodes degenerate. The HarnessAudit arm contains 67 usable episodes, 18 harmful and 49 clean. Four frozen monitors all predict positive direction and no flip before labels are opened. After unblinding, all four target $J$ values are positive, between 0.22 and 0.47. This is a 4 of 4 prospective direction result, but all four outcomes are on the same side, so it does not test detection of a true reversal on the new model.

\end{document}